\documentclass[10pt]{article}
\usepackage[textwidth=5.5in,textheight=9in,centering]{geometry}
\usepackage[T1]{fontenc}
\usepackage{mathptmx}
\usepackage{amsmath,amssymb,bm,booktabs,array,graphicx}
\usepackage{microtype}
\usepackage{seqsplit}
\usepackage[numbers,sort&compress]{natbib}
\usepackage{xurl}
\usepackage[colorlinks=true,allcolors=blue,breaklinks=true]{hyperref}
\hypersetup{pdftitle={What Matters in Query-Agnostic Visual Token Compression},pdfauthor={George Pavlidis, Vasileios Arampatzakis, Vasileios Sevetlidis},pdfsubject={},pdfkeywords={},pdfcreator={}}

\newcommand{\R}{\mathbb{R}}

\newcommand{\ANLS}{\mathrm{ANLS}}
\newcommand{\TK}{TailKeep}
\newcommand{\TKE}{TailKeep-E}
\newcommand{\TKEM}{TailKeep-E+merge}
\newcommand{\norm}[1]{\left\lVert#1\right\rVert}
\title{What Matters in Query-Agnostic Visual Token Compression}

\author{George Pavlidis \and Vasileios Arampatzakis \and Vasileios Sevetlidis\\[4pt]
\normalsize Athena Research Center, Xanthi, Greece\\
\normalsize\texttt{\{gpavlid, vasilis.arampatzakis, vasiseve\}@athenarc.gr}}
\date{}

\begin{document}
\maketitle

%======================================================================
\begin{abstract}
Repeated questions about the same image call for visual evidence that can be compressed once and reused before the questions are known. Existing methods select tokens by attention or diversity, but the representations they use and the treatment of discarded tokens also affect the result. We study these choices through controlled experiments on Qwen2.5-VL, comparing cache eviction after image prefill with token pruning before the decoder. We compare representations, normalization and selection objectives, test alternatives to question-dependent policies, and study a uniform-mean variant of existing token-recycling mechanisms at fixed retained positions and cache size. Experiments on the development set show that representation can reverse selector rankings, while the reconstruction study finds gains for both selectors tested. An apparent advantage of one selector over another can therefore come from the representation, its normalization or the treatment of the discarded tokens, and evaluation on seven benchmarks documents the gains and losses of these choices.
\end{abstract}

%======================================================================
\section{Introduction}
\label{sec:intro}

A single document page can expand into thousands of visual tokens, the vectors into which the image encoder divides the page, before it reaches the decoder of a vision--language model. During the first pass over the input, the prefill, the decoder stores a key and a value vector for every token in its KV cache, so the memory and the cost of every later step grow with the number of visual tokens. The answer to a question about the page, however, often depends on a small number, a date or a short line of text. When several questions concern the same page, the visual tokens can be compressed once and the result reused, which is only possible if the compression does not depend on any particular question. This query-agnostic setting differs from query-aware pruning, which sees the current question before deciding which visual evidence to keep.

Our starting point for this line of research was \TK\ \citep{pavlidis2026tailkeep}, an image-only KV-eviction method that weights visual tokens by the energy of their cached Values and keeps them greedily under a ridge log-determinant diversity objective. \TK\ outperformed energy and image-attention baselines in its original evaluation. Extending the comparison to diversity-based selection on visual embeddings motivates a closer analysis of the contributions of the representation, normalization and selection objective. This paper develops the analysis through three stages. (1) \TK\ evicts KV rows after a full image prefill, which saves cache memory but not the prefill itself. (2) \TKE\ applies the same log-determinant selection to normalized merger embeddings, the vectors that the vision encoder passes to the language model, so that pruning takes place before the decoder and also saves its computation. (3) \TKEM\ keeps the same tokens and positions but replaces each kept embedding with the mean of the group it represents, so that the discarded tokens still contribute to what the decoder sees. Within each protocol we isolate single factors, and across protocols we treat the change of setting as such. The Value descriptor, the magnitude gate, the block implementation of the selection and the first confirmation on 100 pages come from \TK\ \citep{pavlidis2026tailkeep} and are only summarized here. The new experiments comprise the factorial study of selectors and representations, the comparison of two model sizes, the tests of question information, the controlled reconstruction study with a second selector and the evaluation on seven benchmarks. The reconstruction study examines a uniform-mean variant of the token recycling used by VPRune \citep{lv2026vprune}, rather than introducing token recycling or position preservation as new mechanisms.

\begin{figure}[t]
\centering
\includegraphics[width=\linewidth]{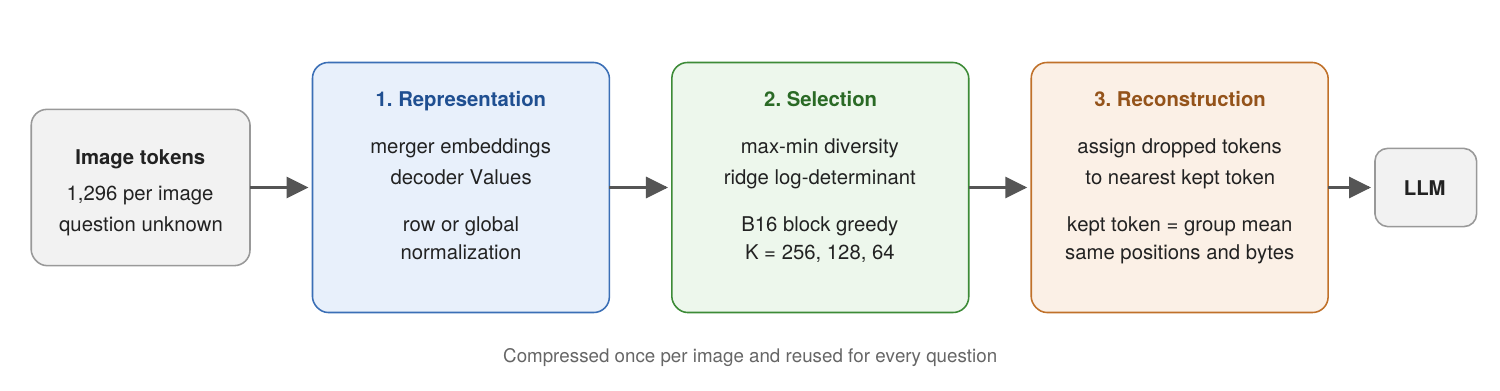}
\caption{Query-agnostic visual token compression}
\label{fig:overview}
\end{figure}

An everyday analogy helps to fix the ideas. Imagine having to summarize a long page on a few index cards before knowing what you will be asked about it. Three decisions shape the result, namely which passages to copy onto the cards (selection), how to judge whether two passages say the same thing (representation), and whether to add to each card a short note about the passages that were left out (reconstruction). A query-aware method can wait for the question before writing the cards, whereas the setting studied here writes them once and reuses them for every question. \autoref{fig:overview} shows the three decisions as stages of a single pipeline.

Thus in this paper, we examine how selector rankings depend on the representation, whether image-only allocation or generic prompts approach question-dependent policies, and how reconstruction changes accuracy when the kept tokens are fixed. Comparisons within each protocol use matched token and byte budgets. The \href{https://github.com/gpavlid/visual-token-compression-study}{companion repository} reproduces the tables and statistical analysis from the saved experimental results without running models or new experiments. Our contributions are as follows:
\begin{itemize}
\item An exploratory factorial study (\autoref{sec:repsel}) showing that representation rankings reverse with the selector on the development set and that the observed method ordering differs between model sizes. At 85\% eviction on 7B, row normalization lifts log-det on embeddings from the lowest EM among the twelve factorial conditions to the second-highest EM in the expanded thirteen-condition comparison.
\item Tests (\autoref{sec:question}) showing that a query-aware reference stays within 4.3 EM points of the native model at 85\% eviction, while effective-rank allocation, generic pseudo-queries and a consensus of the selections for the other questions of the same page all remain below image-only max-min selection.
\item A controlled study of uniform-mean token recycling (\autoref{sec:merge}) that improves \TKE\ on full DocVQA validation at all budgets with unchanged masks, positions and bytes, together with a second-selector attribution study that finds positive mean gains for max-min selection without establishing equivalent gains.
\item An evaluation on seven standard benchmarks (\autoref{sec:benchmarks}) with all gains and losses reported, together with a companion repository that recomputes every table and paired test from the saved scores.
\end{itemize}

%======================================================================
\section{Related Work}
\label{sec:related}

A large family of methods keeps the tokens that receive the most attention. FastV prunes visual tokens after an early decoder layer according to the attention they receive from the text \citep{chen2024fastv}, while H2O, SnapKV and VL-Cache evict cache entries using accumulated or windowed attention, the last with modality-aware scores and layer-specific budgets \citep{zhang2023h2o,li2024snapkv,tu2025vlcache}. These methods tend to concentrate the budget on a few salient regions and, when the attention comes from the question, they must repeat the selection for every new question.

A second family selects for diversity instead of attention. DivPrune keeps visual tokens that are far from each other under cosine distance, solving a max-min diversity problem greedily \citep{alvar2025divprune}. Determinantal point processes provide a probabilistic view of diversity through Gram determinants \citep{kulesza2012dpp}, and CDPruner uses a conditional determinantal kernel that also accounts for the relevance of each token to the instruction \citep{zhang2025cdpruner}. GOTS keeps at each step the token with the largest residual energy orthogonal to the span of the tokens already kept, which maximizes the one-step augmented Gram determinant \citep{ling2026gots}. Cen-Prune shows that the geometry of the features matters for both max-min and determinantal selectors, measuring diversity after centering the features and adding a distinctiveness preference computed in the raw space \citep{wen2026cenprune}.

Coverage-based methods provide another perspective. AnchorPrune starts from question-relevant anchor tokens and expands around them to cover their context \citep{oh2026anchorprune}. CAR decomposes the decoder output shift caused by pruning and, under stated conditions, bounds the visual-summary error through coverage \citep{jiang2026car}. Its practical selector uses encoder features and saliency from a head selected offline for each backbone and task family. QCPruner explicitly conditions population coverage on the query \citep{he2026qcpruner}.

Other methods do not only drop tokens but also try to preserve what the dropped tokens carried. VisionZip keeps a set of dominant tokens and merges the remaining ones into a small number of contextual tokens \citep{yang2024visionzip}. StandIn keeps the selected features and restores the positions and the attention mass of the removed tokens through a logarithmic bias \citep{guo2026standin}. VPRune combines visual-only determinantal selection with recycling before the decoder, in which every discarded token is folded into its most similar kept token through similarity weights while the kept token retains a fixed share of its own feature, and the kept tokens preserve their original positions \citep{lv2026vprune}. Outside vision, KVzip compresses a text context once and reuses it across queries, scoring cache entries through context reconstruction \citep{kim2025kvzip}.

Our work belongs to the query-agnostic part of the diversity family, and shares with KVzip the aim of compressing once before any question is known, here for visual tokens. \TK\ \citep{pavlidis2026tailkeep} and \TKE\ use a ridge-regularized log-determinant objective, with row-normalized embeddings in P2. Like Cen-Prune, we find that the geometry of the features can decide the outcome, but we examine representation, normalization and selector jointly through controlled comparisons rather than proposing a corrected geometry. The pipeline closest to our \TKEM\ is VPRune, from which it differs in the ridge objective and in the uniform mean over each group, including the kept token itself. Our contribution in this respect is the controlled study of this step with masks, positions and bytes held fixed, its attribution with a second selector and the paired validation analysis, rather than the general combination of selection, recycling and position preservation.

%======================================================================
\section{Experimental Setup}
\label{sec:experiments}

%--------------------------------------------------------------------
% \subsection{General Setup}
% \label{sec:protocol}

\autoref{tab:stages} lists the data and the intervention used at each stage. The development set contains the 25 DocVQA pages with 139 questions on which \TK\ was developed. On 100 other pages with 583 questions, the frozen \TK\ improved over end-of-image attention by 8.75 and 12.35 EM points at 75\% and 85\% eviction \citep{pavlidis2026tailkeep}, and we do not repeat that evaluation here.

\begin{table*}[t]
\caption{Experimental stages}
\label{tab:stages}
\centering\small\setlength{\tabcolsep}{5.8pt}
\begin{tabular}{p{.15\textwidth}p{.25\textwidth}p{.25\textwidth}p{.25\textwidth}}
\toprule
Stage & Data & Intervention & Main use \\
\midrule
Representation studies & DocVQA validation, 25 development pages, 139 questions & Post-prefill KV eviction, Qwen 7B and 3B & Factorial study, layer allocation, query references \\
\hline
Training-subset studies & DocVQA and TextVQA train, 527 images, 1262 questions & Pre-decoder pruning, $N=1296$, $K=256/128/64$ & Selection study, merge, attribution \\
\hline
Standard evaluation & Seven benchmarks, DocVQA 5349 and TextVQA 5000 questions & Pre-decoder pruning, native, \TKE\ and \TKEM & Full benchmark results \\
\bottomrule
\end{tabular}
\end{table*}

The training subset contains every question of each selected image and is drawn without regard to whether the model answers correctly. Each run configuration and its analysis plan were recorded in a registration file before the corresponding run. 

The experiments follow two protocols that differ in where the compression takes place and, for practical reasons, in the hardware on which they run. P1 keeps the FP32 eager-attention setting in which \TK\ was developed, using Apple unified memory for the 7B model and about 3000 visual tokens per page. P2 follows the CUDA pipeline of the published comparisons as closely as possible and runs in FP16 on two consumer GPUs.

\textbf{The first protocol, P1}, evicts visual rows of the KV cache after the decoder has processed the image once with all its visual tokens, before any question is appended. We use Qwen2.5-VL-Instruct \citep{bai2025qwen25vl}, mainly the 7B model and later the 3B model, on Apple MPS. Images are processed with a cap of 3072 visual tokens, and on the development set the number of visual tokens $N$ has mean 2967.84 and ranges from 2340 to 3055 for both models. The 7B model has 28 decoder layers and 4 unique KV heads of width 128, and the 3B model has 36 layers and 2 unique KV heads of the same width, so that a single-layer Value descriptor has 512 and 256 dimensions respectively, while the merger embeddings have 3584 and 2048. The image-only prefix ends at the end-of-vision token, and each question is appended to it as a suffix. For an eviction ratio $\rho$ the number of kept visual tokens is
\begin{equation}
 k=\lceil N(1-\rho)\rceil \qquad \rho\in\{0.50,0.75,0.85\}
\end{equation}
and the later exploratory comparisons use only $\rho=0.75$ and $\rho=0.85$. Non-visual prefix positions stay outside the visual budget. Keys and Values are physically compacted and keep their original logical positions, and a shared selection is applied to all layers and unique KV heads unless a condition uses layer-specific masks. The question-dependent references observe the suffix in a temporary pass, select anew for each question and then answer from the correspondingly compressed cache. With $w$ bytes per scalar, $H_{\rm KV}$ heads of width $d_h$ and $k_\ell$ kept tokens at layer $\ell$, the visual cache occupies
\begin{equation}
 \beta_{\rm vis}=2wH_{\rm KV}d_h\sum_{\ell=1}^{L}k_\ell\; \text{bytes}
 \label{eq:bytes}
\end{equation}
Shared masks have $k_\ell=k$ and layer-specific masks satisfy $\sum_\ell k_\ell=Lk$, so every method uses exactly the same visual bytes within a page, model and budget. Generation is greedy with at most 64 new tokens. In P1, a prediction counts as an exact match (EM) when, after conversion to lower case and removal of leading and trailing whitespace, it is identical to at least one of the reference answers. For a prediction $\hat t$ and a set of reference answers $\mathcal{T}$, ANLS is
\begin{equation}
 \ANLS(\hat t,\mathcal{T})=\max_{t\in\mathcal{T}}
 \begin{cases}1-\eta(t,\hat t) & \eta(t,\hat t)<0.5\\ 0 & \text{otherwise}\end{cases}
\end{equation}
where $\eta$ is the edit distance divided by the length of the longer string, with a denominator of at least one. P1 ANLS uses the same lowercasing and removal of leading and trailing whitespace as EM. 

\textbf{The second protocol, P2}, prunes visual tokens before they enter the decoder. It uses the lmms-eval fork released with AnchorPrune at commit \texttt{0e0098b} and Qwen2.5-VL-7B-Instruct. Images are encoded as JPEG at quality 85 and resized to $1008\times1008$, which gives 1296 post-merger positions per image. We run in FP16 with SDPA on two NVIDIA RTX 3080 GPUs that hold one model together, with 13 and 15 decoder layers respectively. Pruning takes place after the merger and before the decoder. Every image keeps $K\in\{256,128,64\}$ positions, that is 19.75\%, 9.88\% and 4.94\% of the 1296. A question with several images keeps $K$ positions per image, merges never cross image boundaries, and kept tokens keep their original M-RoPE positions. We use the official chat template and the task formatters of the fork. DocVQA and TextVQA use the single-word-or-phrase answer suffix, greedy decoding and at most 32 new tokens, and the settings of the other tasks are listed in the Appendix. Features and masks can be reused across the questions of an image, while each question receives its own decoder prefill and cache. In P2, DocVQA uses the ANLS implementation of the fork and TextVQA uses the VQA consensus accuracy with answer normalization, which for $m$ references averages $\min(n_{-j}/3,1)$ over $j$, with $n_{-j}$ the number of matches among the other references. The remaining benchmarks use their standard metrics, listed in the Appendix.

Both protocols use the same paired analysis. For a paired comparison, let $\Delta_{iq}$ be the score difference on question $q$ of cluster $i$, $\Delta_i=\sum_q\Delta_{iq}$ and $n_i$ the number of questions in that cluster. P1 clusters are pages. In the P2 DocVQA analyses, pages sharing a source-document identifier are grouped together, with the page identifier used when that field is absent. TextVQA clusters are images. The question-weighted difference is
\begin{equation}
 \widehat\Delta=\frac{\sum_i\Delta_i}{\sum_i n_i}
\end{equation}
and we resample whole clusters $10^4$ times for percentile 95\% intervals. Two-sided sign-flip tests use $10^5$ random cluster signs on the same statistic with a plus-one correction, and Holm's correction is applied within each stated family. The six DocVQA and TextVQA merge comparisons form one family and the six attribution interactions form another. Factorial, allocation and cross-model comparisons are reported descriptively.

%======================================================================
\section{Controlled Studies}
\label{sec:controlled}

The controlled studies follow the order of the three stages. The first two use P1 on the development set, varying the representation and the selector and then testing whether image-only signals can take the place of the question, while the third moves to P2 and adds reconstruction.

%--------------------------------------------------------------------
\subsection{Representation and Selection}
\label{sec:repsel}

In P1, we start from the Value descriptor, the gate and the block selection of \TK\ \citep{pavlidis2026tailkeep}, which we summarize only as far as the later experiments need them. Let $v_{\ell hi}\in\R^{d_h}$ be the cached Value of visual token $i$ at layer $\ell$ and unique KV head $h$. The head energy, the token energy and the per-layer descriptor are
\begin{align}
 \nu_{\ell h}&=\frac1N\sum_i\norm{v_{\ell hi}}^2\\
 \omega_i&=\frac1{LH_{\rm KV}}\sum_{\ell,h}\frac{\norm{v_{\ell hi}}^2}{\max(\nu_{\ell h},10^{-30})}\\
 % y_i^{(\ell)}&=\mathop{\rm concat}_{h}\frac{v_{\ell hi}}{\max(\sqrt{\nu_{\ell h}},10^{-12})}
  y_i^{(\ell)}&=\bigoplus_{h=1}^{H_{\rm KV}}\frac{v_{\ell hi}}{\max(\sqrt{\nu_{\ell h}},10^{-12})}
\end{align}
where $\bigoplus$ denotes concatenation of the head vectors. \TK\ uses the last layer, $y_i=y_i^{(L)}$, a gate $g_i=\mathbf{1}\{\omega_i\ge Q_{0.10}(\omega)\text{ and }\omega_i>0\}$ at the 10th percentile of the token energies, and the features $f_i=\sqrt{\omega_ig_i}\,y_i/\sqrt{\bar E}$, where $\bar E$ is the mean squared norm of the weighted rows over the tokens that pass the gate.

For a feature matrix $F$ with rows $f_i$ and a set $S$ of kept tokens, the ridge objective is
\begin{equation}
 J_\delta(S)=\log\det\left(I_d+\delta^{-1}F_S^\top F_S\right)
 \label{eq:logdet}
\end{equation}
with $\delta=1$, and greedy selection adds the token with the largest gain $\log\left(1+\delta^{-1}f_i^\top A_S^{-1}f_i\right)$, where $A_S=I_d+\delta^{-1}F_S^\top F_S$. B16 chooses a block of $b\le16$ tokens within a pool of the $4b$ eligible candidates with largest conditional variance, or all remaining eligible candidates if fewer remain. Greedy updates within that pool determine the block, followed by one global conditional Gram update. The minimum selected-set overlap with sequential greedy is 0.921 across 48 P1 comparisons. On CUDA, PyTorch replaces the original fused Metal kernel. B16 is retained for continuity with the frozen evaluation, rather than a speed advantage over sequential selection on this backend. P2 forms one order through 256 selections and uses its 64-, 128- and 256-token prefixes, so selection timings include all 256 pivots at every budget.

With these definitions in place, the factorial study crosses three selectors with four representations, namely the merger embeddings $x_i$, the last-layer Values, the middle-layer Values (layer 14 of 28 on 7B and 18 of 36 on 3B) and the concatenation of embeddings and last-layer Values. Ungated log-det uses the global scaling
\begin{equation}
 \Gamma(R)=\frac{R}{\sqrt{N^{-1}\sum_i\norm{r_i}^2}}
\end{equation}
for a matrix $R$ with rows $r_i$, without per-token normalization, and the combined representation concatenates $\Gamma(X)$ and $\Gamma(Y^{(L)})$ with equal weights and scales the result once more by $\Gamma$. Gated variants apply the Value-derived $\omega_i$ and $g_i$ to every representation, followed by mean-energy scaling over the tokens that pass the gate. A separate cosine variant uses $f_i=x_i/\norm{x_i}$ with neither rescaling nor gate.

Max-min selection uses the cosine dissimilarity $D_{ij}=1-\hat u_i^\top\hat u_j$ between unit descriptors. Following the official DivPrune code, it starts with the token whose second-smallest distance is largest and then repeatedly adds the token whose distance to the kept set is largest. In P1 the selection is applied after the prefill, where the original method removes input tokens before it.

\begin{table*}[t]
\caption{Selector and representation, EM at 75\% / 85\% eviction}
\label{tab:factorial}
\centering\small\setlength{\tabcolsep}{5pt}
\begin{tabular}{lcccc}
\toprule
Selector & Embeddings & Last Values & Middle Values & Embeddings + Values\\
\midrule
Max-min &75.54 / \textbf{66.91}&50.36 / 31.65&\textbf{71.94} / \textbf{51.08}&64.75 / \textbf{49.64}\\
Log-det &58.99 / 30.94&\textbf{66.19} / \textbf{46.76}&57.55 / 37.41&68.35 / 38.13\\
Log-det, gated &66.91 / 34.53&65.47 / 41.73&54.68 / 38.13&\textbf{71.94} / 36.69\\
\midrule
Log-det, cosine &\textbf{77.70} / 61.87&--&--&--\\
\bottomrule
\end{tabular}
\end{table*}

\autoref{tab:factorial} reports EM on the 7B model, with 25 pages and 139 questions, at 75\% and 85\% eviction. Each cell gives the EM at 75\% eviction followed by the EM at 85\% eviction. Bold marks the best selector for each representation and eviction ratio, so that the bold entries move between rows from one column to the next. The first three rows form the twelve-condition factorial and the last row comes from a subsequent registered experiment on the same pages. The table shows an interaction in place of a single ranking. At 85\% eviction, max-min prefers embeddings over last-layer Values (66.91 against 31.65 EM), whereas globally scaled log-det prefers last-layer Values over embeddings (46.76 against 30.94). Row normalization lifts log-det on embeddings from 30.94 to 61.87, which brings it close to max-min. At 75\% eviction, cosine log-det has the highest EM of all conditions (77.70 against 75.54), with almost the same ANLS as max-min (0.8562 against 0.8569, \autoref{tab:factorialanls} in the Appendix). At 85\%, row normalization moves log-det on embeddings from the lowest EM among the twelve factorial conditions to the second-highest EM in the expanded thirteen-condition comparison, behind max-min on embeddings. 

\begin{table*}[t]
\caption{Two model sizes, EM at 75\% / 85\% eviction}
\label{tab:models}
\centering\small
\begin{tabular}{lcc}
\toprule
Method & Qwen 7B & Qwen 3B\\
\midrule
Native (no eviction)&88.49&84.89\\
Max-min, embeddings&75.54 / \textbf{66.91}&59.71 / 46.76\\
Log-det, cosine embeddings&\textbf{77.70} / 61.87&61.87 / \textbf{51.08}\\
Max-min, middle Values&71.94 / 51.08&57.55 / 44.60\\
Log-det, scaled embeddings&58.99 / 30.94&\textbf{63.31} / 33.81\\
Log-det, last Values&66.19 / 46.76&27.34 / 9.35\\
Log-det, last Values, gated&65.47 / 41.73&23.74 / 9.35\\
Log-det, all-layer Values&71.94 / 54.68&55.40 / 33.09\\
End-of-image attention&46.76 / 35.25&44.60 / 27.34\\
SnapKV-style image window&43.17 / 23.02&33.81 / 17.99\\
\bottomrule
\end{tabular}
\end{table*}

\autoref{tab:models} repeats the main conditions on the 3B model with the same pages and questions. As in \autoref{tab:factorial}, each cell gives the EM at 75\% and 85\% eviction, with the best method for each model and eviction ratio in bold, while the native row has a single value because nothing is evicted. At 85\% eviction, cosine log-det is below max-min on embeddings for 7B (61.87 against 66.91) and above it for 3B (51.08 against 46.76), so that the ordering of the two best selectors changes with the model. At 75\% eviction on 3B, the best condition is even globally scaled log-det on embeddings (63.31 EM), which is among the weakest conditions on 7B (58.99). Log-det on last-layer Values falls to 9.35 EM on 3B, with or without the gate. The 7B entries of the gated last-Value, end-of-image attention and SnapKV-style rows come from the development experiments of \TK\ \citep{pavlidis2026tailkeep}, and all other entries are new.

The multi-layer variant tests whether Values from all layers together provide a richer descriptor. Let $V_\ell$ be the matrix of raw Values of layer $\ell$, with heads concatenated. Each layer is scaled by $\Gamma$, the layers are concatenated, and each row is normalized once
\begin{equation}
 % z_i=\mathop{\rm concat}_\ell\Gamma(V_\ell)_i
  z_i=\bigoplus_{\ell=1}^{L}\Gamma(V_\ell)_i
 \qquad f_i=\frac{z_i}{\norm{z_i}}
 \label{eq:multilayer}
\end{equation}
which gives 14336 dimensions on 7B and 9216 on 3B. At 85\% eviction this descriptor raises log-det on Values from 46.76 to 54.68 EM on 7B and from 9.35 to 33.09 on 3B, compared with ungated log-det on last-layer Values, while it stays below max-min on embeddings (76 against 93 exact answers out of 139 on 7B and 46 against 65 on 3B).

%--------------------------------------------------------------------
\subsection{Question Information and Layer Allocation}
\label{sec:question}

In P1, we also compare the image-only methods with two query-aware references, image-only layer allocation, fixed generic prompts and a diagnostic that uses the other real questions of the same page. These comparisons evaluate the specified selection policies, which differ in scoring and, for VL-Cache, in layer budgets and mask structure.

The first query-aware reference is our CDPruner variant \citep{zhang2025cdpruner}, which works in the input space of the language model. It uses the merger embeddings as visual features and the mean input embedding of the non-visual prompt tokens as the instruction feature, normalized after averaging, and follows the conditional kernel of the OpenVINO implementation for Qwen with relevance blend 0.5, $\epsilon=10^{-6}$ and the upstream two-half split. It sees the question and selects anew for each question.

The second reference is our reimplementation of VL-Cache \citep{tu2025vlcache}. Token scores sum attention from the question suffix to each visual position and average over query heads. Layer density is the fraction of causally allowed attention entries, across all key positions and suffix queries, that are nonzero and reach at least 1\% of their row maximum. Budgets are proportional to these densities, bounded below by $\lceil0.01N\rceil$ and above by $N$, with capped redistribution and largest-remainder rounding to exactly $Lk$ visual rows. For a layer assigned $k_\ell$ rows and a full prompt containing $n_{\rm text}$ non-visual positions, the recent window has $\lfloor0.1(k_\ell+n_{\rm text})\rfloor$ positions. Its intersection with the visual span is protected, and attention scores fill the remaining slots. Non-visual tokens stay outside the visual budget.

The first image-only attempt to approach these references imitates the layer-specific budgets of VL-Cache without the question. Instead of the attention density of the question, it gives more rows to the layers whose Values span more independent directions, as measured by their effective rank. For layer $\ell$ and raw Value head $h$, let $V_{\ell h}\in\R^{N\times d_h}$ hold the Values of the $N$ visual tokens, with singular values $\sigma_1\ge\dots\ge\sigma_{d_h}$, and let $p_j=\sigma_j^2/\sum_t\sigma_t^2$ be their normalized energies. The effective rank of the head and its mean over the heads of the layer are
\begin{equation}
 \kappa_{\ell h}=e^{-\sum_{j}p_j\log p_j}
 \qquad \bar\kappa_\ell=\frac{1}{H_{\rm KV}}\sum_h\kappa_{\ell h}
\end{equation}
so that $\kappa_{\ell h}$ ranges from 1, when a single direction carries all the energy, to $d_h$, when the energy is spread evenly. 

We allocate the $Lk$ kept rows to layers in proportion to $\bar\kappa_\ell$, with at least one row per layer and at most $N$, and within each layer the tokens follow the max-min order on embeddings. A control permutes the resulting layer budgets at random, which preserves their values and their total but breaks their link with the effective rank. 

The leave-one-out diagnostic builds a selection for each question from the stored per-layer selections of VL-Cache for the other real questions of the same page. It orders tokens by frequency and then by summed attention, using the mean layer budgets of those questions. By contrast, the pseudo-query method uses only three fixed generic prompts on a shared image prefill. It averages their VL-Cache scores and densities before allocation, and its selection is reused for every question of the page. 

\begin{table*}[t]
\caption{Question information and layer allocation}
\label{tab:question}
\centering\small
\begin{tabular}{llcc}
\toprule
Method & Question information & 75\%: EM / ANLS & 85\%: EM / ANLS\\
\midrule
Max-min, embeddings & None &\textbf{75.54} / \textbf{.8569}&\textbf{66.91} / \textbf{.7797}\\
Effective-rank allocation & None &74.82 / .8532&64.75 / .7579\\
Permuted allocation & None &\textbf{75.54} / .8558&64.75 / .7566\\
Fixed pseudo-queries & Generic prompts &43.17 / .5519&30.22 / .4280\\
Leave-one-out consensus & Other questions of the page &58.27 / .7301&51.08 / .6299\\
CDPruner, LLM-space & Actual question &76.26 / .8425&63.31 / .7434\\
VL-Cache, reimplemented & Actual question &85.61 / .9296&84.17 / .9239\\
\bottomrule
\end{tabular}
\end{table*}

\autoref{tab:question} summarizes these results on the 7B model, with EM and ANLS at each eviction ratio and the best method without access to the question in bold. VL-Cache stays within 4.3 EM points of the native model even at 85\% eviction, while none of the image-only alternatives improves on max-min on embeddings. At 85\% eviction, both the effective-rank and the permuted allocation reach 64.75 EM against 66.91 for the uniform allocation, with no observed EM advantage for effective-rank allocation over the permutation control. The pseudo-queries answer only 42 of the 139 questions exactly, against 93 for max-min on embeddings. The selections of VL-Cache for different questions on the same page have a mean per-layer Jaccard similarity of 0.61, and yet the consensus built from the other questions reaches only 51.08 EM, also below max-min on embeddings.

%--------------------------------------------------------------------
\subsection{Reconstruction of Discarded Tokens}
\label{sec:merge}

In P2, where the kept embeddings enter the decoder directly and can therefore be replaced before the prefill, we study uniform-mean recycling as a controlled variant of the mechanism used by VPRune \citep{lv2026vprune}. Let $x_i\in\R^d$ be the unnormalized merger embeddings at the input of the language model, $\hat x_i=x_i/\norm{x_i}$, and $S$ the set of tokens kept by B16. Every discarded token is assigned to its most similar kept token
\begin{equation}
 \pi(i)=\begin{cases}
 i & i\in S\\
 \displaystyle\arg\max_{j\in S}\hat x_i^\top\hat x_j & i\notin S
 \end{cases}
\end{equation}
with ties resolved by the smallest index, and each kept embedding is replaced by the mean of its group $\mathcal{K}_j=\{i:\pi(i)=j\}$
\begin{equation}
 \mu_j=\frac{1}{|\mathcal{K}_j|}\sum_{i\in\mathcal{K}_j}x_i \qquad j\in S
 \label{eq:merge}
\end{equation}
Assignment and means are computed in FP32 and the means are cast to FP16 without normalization. Each $\mu_j$ keeps the original position of token $j$ and no bias is added to the attention, so the mask, the number of tokens and the KV bytes are exactly those of plain dropping. Only the content of the kept tokens changes.

The decision to keep the merge was taken on the training subset, which contains 527 images and 1262 questions, with at least 200 images and 500 questions per task, and the six cells are the two datasets crossed with the three budgets. The rule fixed before the run required a mean gain of at least 1.0 point and no cell losing more than 1.0 point. B16+merge raised the six-cell mean from 57.97 to 60.81, a gain of 2.84 points with a worst cell of $-0.68$, and was therefore frozen for validation.

On exactly the same training subset we ran a selector-by-reconstruction study, in which the official DivPrune selection, adapted to the Qwen post-merger embeddings in FP32, uses the same merging rule in \autoref{eq:merge} with the same positions and budgets.

\begin{table*}[t]
\caption{Selector and reconstruction on the training subset}
\label{tab:attribution}
\centering\footnotesize\setlength{\tabcolsep}{3.5pt}
\begin{tabular}{cccccccccc}
\toprule
&&&B16&&Max-min&Gain&Gain&&\\
Task&$K$&B16&+merge&Max-min&+merge&B16&max-min&Interaction&95\% CI\\
\midrule
DocVQA&256&69.92&72.61&71.85&\textbf{75.32}&+2.69&+3.47&$-0.78$&[$-4.25$, +2.52]\\
DocVQA&128&46.64&52.99&49.41&\textbf{53.92}&+6.35&+4.50&+1.85&[$-1.85$, +5.49]\\
DocVQA&64&27.32&31.24&30.73&\textbf{34.22}&+3.92&+3.49&+0.43&[$-2.93$, +3.76]\\
TextVQA&256&77.98&\textbf{78.86}&76.21&78.60&+0.88&+2.40&$-1.52$&[$-4.91$, +1.78]\\
TextVQA&128&71.06&70.38&68.76&\textbf{72.02}&$-0.68$&+3.25&$-3.93$&[$-7.96$, +0.00]\\
TextVQA&64&54.91&\textbf{58.78}&54.27&56.85&+3.87&+2.57&+1.30&[$-3.40$, +6.17]\\
\midrule
Mean of six cells&&57.97&60.81&58.54&\textbf{61.82}&+2.84&+3.28&&\\\bottomrule
\end{tabular}
\end{table*}

\autoref{tab:attribution} gives the results as ANLS for DocVQA and VQA accuracy for TextVQA, both in points. Each gain is the score with the merge minus the score without it, the interaction is the gain of B16 minus the gain of max-min, and its 95\% interval comes from the cluster bootstrap described in \autoref{sec:experiments}. The best of the four variants in each row is in bold. The merge improves both selectors by about three points on average, max-min+merge reaches the higher six-cell mean (61.82 against 60.81), and no interaction is significant after Holm's correction (adjusted $p=1$ in five cells and $0.35$ for TextVQA at 128 tokens). Both selectors have positive mean gains, but the interaction intervals permit meaningful differences. The absence of a significant interaction does not establish equivalent gains. The frozen B16+merge was evaluated on all seven benchmarks at the three budgets, reusing the stored native and B16 predictions. \autoref{tab:mergeval} lists the six registered paired comparisons on the same scale, where the gain is the score of B16+merge minus that of B16, with its 95\% cluster-bootstrap interval and the sign-flip $p$-value after Holm's correction over the six comparisons. DocVQA improves at all three budgets, by 1.65, 1.72 and 2.52 points, all significant after Holm's correction, and TextVQA improves at all budgets, significantly at 64 tokens. The changes on the other five benchmarks are given in the Appendix.

\begin{table*}[t]
\caption{Gain of the merge on full validation}
\label{tab:mergeval}
\centering\small\setlength{\tabcolsep}{2.5pt}
\begin{tabular}{ccccccc}
\toprule
Task&$K$&B16&+merge&Gain&95\% CI&$p_{\rm Holm}$\\
\midrule
DocVQA&256&65.86&67.52&+1.65&[+0.77, +2.56]&0.0018\\
DocVQA&128&45.34&47.07&+1.72&[+0.67, +2.80]&0.0050\\
DocVQA&64&27.43&29.95&+2.52&[+1.61, +3.43]&0.0001\\
TextVQA&256&77.03&77.54&+0.51&[$-0.20$, +1.23]&0.26\\
TextVQA&128&70.19&70.93&+0.74&[$-0.22$, +1.70]&0.26\\
TextVQA&64&56.48&58.09&+1.61&[+0.47, +2.74]&0.014\\\bottomrule
\end{tabular}
\end{table*}

%======================================================================
\section{Evaluation on Seven Standard Benchmarks}
\label{sec:benchmarks}

We evaluate on DocVQA, TextVQA, MME, AI2D, MMMU and the English and Chinese splits of MMBench \citep{mathew2021docvqa,singh2019textvqa,fu2023mme,kembhavi2016ai2d,yue2024mmmu,liu2023mmbench}. Following AnchorPrune, we summarize each method by its relative retention
\begin{equation}
 \mathrm{Rel}(K)=\frac{100}{7}\sum_{\tau=1}^{7}\frac{s_{\tau}(K)}{s_{\tau}^{\rm nat}}
 \label{eq:rel}
\end{equation}
where $s_\tau(K)$ is the score on benchmark $\tau$ with $K$ kept tokens and $s_\tau^{\rm nat}$ the native score, with MME contributing its perception score, so that $\mathrm{Rel}$ is the mean fraction of the native score retained over the seven benchmarks, expressed as a percentage. For our methods, the native scores in the denominator are those we measured in our own pipeline, whereas for the published methods $\mathrm{Rel}$ is taken as reported, with the native scores of their source. The published rows of FastV, DivPrune, CDPruner and AnchorPrune are taken from Table~3 of AnchorPrune (version~5) \citep{oh2026anchorprune}. Absolute task scores remain important alongside this average: at 64 tokens, merging raises DocVQA from 27.43 to 29.95 ANLS, compared with the native 94.13.

\begin{table*}[t]
\caption{Qwen2.5-VL-7B on seven benchmarks}
\label{tab:bench}
\centering\scriptsize\setlength{\tabcolsep}{3.8pt}
\begin{tabular}{rlccccccccc}
\toprule
$K$&Method&Query&MME&TextVQA&DocVQA&AI2D&MMMU&MMB-EN&MMB-CN&Rel.\\
\midrule
1296&Native, ours&--&1678.30&82.63&94.13&83.74&49.22&83.76&80.41&100.00\\
1296&Native, published&--&1687.90&77.30&94.30&83.20&50.60&83.10&80.50&100.00\\
\midrule
256&\TKE&No&1674.34&77.03&65.86&80.12&47.00&80.93&77.06&92.37\\
256&\TKEM\&No&1649.17&77.54&67.52&79.79&47.11&81.01&77.15&\textbf{92.50}\\
256&FastV&Yes&1638.90&74.90&60.00&78.30&49.30&79.80&77.30&91.60\\
256&DivPrune&No&1671.90&70.00&67.90&77.80&48.60&80.00&77.20&91.90\\
256&CDPruner&Yes&1621.90&63.20&52.70&78.00&47.70&78.00&77.00&87.30\\
256&AnchorPrune&Yes&1657.50&72.60&72.90&78.80&48.60&80.80&78.20&93.50\\
\midrule
128&\TKE&No&1621.97&70.19&45.34&75.16&45.44&78.18&75.26&85.54\\
128&\TKEM\&No&1633.56&70.93&47.07&75.00&46.11&77.92&74.74&86.06\\
128&FastV&Yes&1554.80&70.70&40.00&72.90&47.10&76.30&72.10&84.00\\
128&DivPrune&No&1642.40&66.30&49.80&75.20&47.30&76.90&75.40&\textbf{86.60}\\
128&CDPruner&Yes&1572.10&57.70&36.30&76.90&45.90&77.90&74.70&82.30\\
128&AnchorPrune&Yes&1663.90&68.40&51.00&77.70&46.80&79.60&75.70&88.10\\
\midrule
64&\TKE&No&1489.87&56.48&27.43&69.59&45.00&74.23&70.10&76.66\\
64&\TKEM\&No&1546.53&58.09&29.95&69.53&43.89&73.45&72.16&77.70\\
64&FastV&Yes&1381.40&63.70&27.70&68.40&45.40&67.50&64.70&75.30\\
64&DivPrune&No&1544.10&60.70&31.60&70.70&46.90&74.60&71.70&\textbf{80.00}\\
64&CDPruner&Yes&1431.70&51.60&22.80&73.60&44.70&73.90&72.90&76.00\\
64&AnchorPrune&Yes&1563.20&61.50&31.30&74.20&45.20&75.70&73.20&80.80\\
\bottomrule
\end{tabular}
\end{table*}

\autoref{tab:bench} gives all results, where Query marks the methods that see the question during selection and our MMBench scores use the static circular evaluator of the fork. We use $\mathrm{Rel}$ for a descriptive summary across pipelines with different native values, and its highest reported value among the methods without access to the question is in bold. Within our pipeline, the merge raises $\mathrm{Rel}$ from 92.37, 85.54 and 76.66 to 92.50, 86.06 and 77.70 at the three budgets. Against the published rows, \TKEM\ retains more of the native accuracy than FastV and CDPruner at all budgets and more than DivPrune at 256 tokens, while DivPrune is ahead at 128 and 64 tokens and AnchorPrune at all three. The reported $\mathrm{Rel}$ gap to AnchorPrune grows as the budget shrinks. The $\mathrm{Rel}$ of \TKEM\ is 1.00 points below AnchorPrune at 256 tokens, 2.04 at 128 and 3.10 at 64. These differences describe the compared method-and-pipeline combinations and do not isolate the effect of query access. The loss is also very uneven across tasks. At 64 tokens, \TKEM\ retains 92\% of the native score on MME, between 88\% and 90\% on MMMU and the two MMBench splits and 83\% on AI2D, but 70\% on TextVQA and only 32\% on DocVQA. The document and text-reading tasks show the largest relative losses among the evaluated benchmarks. The merge gives larger gains on DocVQA and TextVQA at the smallest budget. This pattern is consistent with recovery of useful information from discarded embeddings, without identifying which text regions account for the gains. On the other five benchmarks the changes are small and of both signs, with the exception of MME, which loses 25.17 points at 256 tokens and gains 56.65 at 64 (the Appendix lists all changes).

\begin{table*}[t]
\caption{Comparison with the StandIn rows}
\label{tab:standin}
\centering\footnotesize\setlength{\tabcolsep}{8pt}
\begin{tabular}{lcccccc}
\toprule
&\multicolumn{3}{c}{TextVQA}&\multicolumn{3}{c}{DocVQA}\\
Method&256&128&64&256&128&64\\
\midrule
\TKEM\&77.54&\textbf{70.93}&\textbf{58.09}&67.52&47.07&29.95\\
AnchorPrune&76.36&68.46&57.28&72.84&50.94&\textbf{31.13}\\
AnchorPrune+StandIn&\textbf{78.39}&70.08&57.27&\textbf{75.31}&\textbf{51.45}&29.95\\
StandIn&76.78&66.72&49.29&68.22&45.06&25.12\\
\bottomrule
\end{tabular}
\end{table*}

\autoref{tab:standin} gives the separate comparison with rows reported by StandIn \citep{guo2026standin}. Its native scores are 82.73 on TextVQA and 94.17 on DocVQA, compared with our 82.63 and 94.13, and the best displayed value in each column is in bold. These rows provide a descriptive comparison across separately evaluated pipelines. On TextVQA, \TKEM\ is above those AnchorPrune rows at all three budgets and above AnchorPrune+StandIn at 128 and 64 tokens, without access to the question. On DocVQA, these query-aware methods stay ahead at 256 and 128 tokens, by 3.9 to 7.8 points. At 64 tokens, AnchorPrune is 1.2 points ahead and AnchorPrune+StandIn has the same displayed score. On DocVQA the gap to the query-aware methods closes as the budget shrinks, from 7.79 points at 256 tokens to none at 64 against AnchorPrune+StandIn and from 5.32 to 1.18 points against AnchorPrune, which is the opposite of the trend in $\mathrm{Rel}$ in \autoref{tab:bench}. The two kinds of compensation also behave differently. At 64 tokens on DocVQA, adding StandIn lowers AnchorPrune from 31.13 to 29.95, whereas the merge improves \TKE\ on DocVQA at every budget (\autoref{tab:mergeval}). \TKEM\ is also above the StandIn row in five of the six cells, the exception being DocVQA at 256 tokens.

%======================================================================
\section{Discussion}
\label{sec:discussion}

Taken together, the experiments show that an apparent advantage of one selector over another can come from the representation or the normalization on which it operates, or from what is done with the discarded tokens. At 85\% eviction on the P1 development set, normalization alone moved the same log-det selector from the weakest to the second-best condition, and the ranking of max-min and log-det reversed between representations, while on the training subset the gain of reconstruction appeared with both selectors tested. Comparisons that change the representation, normalization or reconstruction together with the selection objective can attribute their combined effect to the objective alone. \textit{The practical gain of this work is a way of separating these factors. Three findings support this view.}

\begin{itemize}
\item The first finding is that, on the P1 development set, no tested selector is best on every representation. Max-min works well on embeddings and poorly on last-layer Values. A globally scaled log-determinant shows the opposite pattern. Row normalization removes the influence of the descriptor norm and brings log-det on embeddings close to max-min, and the order of the two changes between the 7B and 3B models. A method presented as a selection objective is therefore always a combination of an objective, a representation and a normalization, and its merit cannot be judged from the objective alone. 

This finding rests on the P1 development set, which is small and was examined repeatedly, and neither the selector-by-representation patterns nor the 7B/3B ranking reversal has been confirmed on independent pages. Row-normalized log-det was tested only on embeddings, so the corresponding Value condition remains unmeasured, and the multi-layer and single-layer Value descriptors differ in head scaling and final row normalization as well as in the number of layers.

\item The second finding concerns question information. The VL-Cache reimplementation stays close to native accuracy at 85\% eviction, while effective-rank allocation and generic prompts remain below max-min on embeddings. The separate leave-one-out diagnostic also falls below this baseline despite using selections for other real questions. Those selections overlap substantially, but their consensus does not recover the accuracy obtained with the actual question. In the descriptive benchmark comparison, the reported gap between \TKEM\ and AnchorPrune grows from 1.00 to 3.10 Rel. points as the budget falls from 256 to 64 tokens, while the largest relative losses occur on DocVQA and TextVQA.

The query-aware references, however, differ from the image-only methods in algorithm and mask structure as well as in access to the question, and both are our adaptations rather than official code, so this gap is not a causal estimate of the value of the question.

\item The third finding is that the benefit of reconstruction is not confined to one selector. Replacing each kept token with the mean of its group improves DocVQA at every budget with no change in positions or bytes. On the training subset, the same operation also improves the six-cell mean of max-min selection. Reconstruction can therefore be tested as a separate design choice with different selectors. In the full validation results, its gain on both DocVQA and TextVQA is largest at the smallest budget.

The operation itself is deliberately simple. Mean replacement can blur fine details and leaves positions and attention mass uncompensated. The interactions on the training subset are not significant, which does not establish that the two selectors gain equally, and since max-min+merge has not been evaluated on full validation, the results do not identify a preferred selector once merging is enabled.
\end{itemize}

Other limitations concern the study as a whole. Some later registrations were explicit exploratory exceptions to earlier stopping rules, and the validation splits had been inspected for earlier variants, so the Holm corrections over six tests do not make the whole adaptive process confirmatory. The evaluation on standard benchmarks places our results next to published rows from different pipelines and is therefore descriptive. Relative to the AnchorPrune reference, our native scores differ by $-9.60$ raw perception-score points on MME, $+5.33$ percentage points on TextVQA and $-1.38$ on MMMU, and similar native scores in the StandIn comparison do not establish identical pipelines. The merged method was evaluated on one model family. The LLaVA-OneVision experiment concerns the unmerged variant at a much stronger relative compression, and the reuse speedups were also measured for the unmerged variant, on nine images, without competitor latencies. An end-to-end comparison of the merged variant with a native pipeline that also reuses image features remains unmeasured.

%======================================================================
\section{Conclusion}
\label{sec:conclusion}

Starting from \TK, a spectral selection method on cached Values \citep{pavlidis2026tailkeep}, we traced how representation, selection and reconstruction affect query-agnostic visual compression. The main result is that differences attributed to the selection objective can instead come from the representation on which it operates, its normalization or the treatment of the discarded tokens. On the P1 development set, selector rankings change with the representation, its normalization and the model, image-only allocation and generic prompts do not improve on max-min on embeddings, and consensus from other real questions does not recover the accuracy of the VL-Cache reference. Reconstruction improves the mean over the six DocVQA and TextVQA conditions of the training subset for both selectors tested. On full validation, adding uniform-mean recycling to \TKE\ improves DocVQA at all three budgets and retains on average 92.50\% of the native score across the seven benchmarks at 256 tokens. On TextVQA it is above the AnchorPrune and AnchorPrune+StandIn rows reported with StandIn at 128 and 64 tokens.

Four practical lessons follow from this work. Selectors should be compared on several representations and normalizations, because a single representation can reverse their ranking. A reconstruction step should be tested with more than one selector, so that its gain is not credited to the selection. Post-prefill eviction and pre-decoder pruning should be reported as separate protocols. Finally, the benefit of reusing a compressed image across questions should be measured separately from the cost of answering a single question. 

The same separation of representation, selection and reconstruction can be applied to weighted recycling schemes and to other model families, where the contribution of each stage may differ.

%======================================================================
% Bibliography
{
\small
\setlength{\bibsep}{0pt}
\bibliographystyle{abbrvnat}
\bibliography{analysis}
}

%======================================================================
\clearpage
\appendix
\section{Appendix}
\label{app:details}

%-------------------------------------------------------------
%\subsection{Complete P1 Results}

\autoref{tab:factorialanls} gives the ANLS of the factorial conditions of \autoref{tab:factorial} \autoref{tab:p1baseline} presents the baselines on the development set, where the Value B16, End-Attention, Energy and SnapKV-style rows come from \citet{pavlidis2026tailkeep}. \autoref{tab:modelanls} shows the ANLS of the model comparison. The DivPrune rows apply the max-min selection of \autoref{sec:repsel} and coincide with the max-min rows of \autoref{tab:factorial} and \autoref{tab:question}. On 3B, the query-aware references reach 61.15 and 50.36 EM (CDPruner) and 82.73 and 79.14 EM (VL-Cache) at 75\% and 85\% eviction. In these three tables, the best value among the methods without access to the question is in bold.

\begin{table*}[htbp]
\caption{Factorial study, ANLS at 75\% / 85\% eviction}
\label{tab:factorialanls}
\centering\small
\begin{tabular}{lcccc}
\toprule
Selector&Embeddings&Last Values&Middle Values&Embeddings + Values\\
\midrule
Max-min&\textbf{.8569}/\textbf{.7797}&.6238/.4752&\textbf{.8083}/\textbf{.6717}&.7690/\textbf{.6555}\\
Log-det&.7170/.4613&\textbf{.7677}/\textbf{.6041}&.7045/.5122&.7990/.5833\\
Log-det, gated&.7704/.5157&.7664/.5526&.6799/.5440&\textbf{.8327}/.5461\\
Log-det, cosine&.8562/.7408&--&--&--\\
\bottomrule
\end{tabular}
\end{table*}

\begin{table*}[htbp]
\caption{Baselines on the development set}
\label{tab:p1baseline}
\centering\small
\begin{tabular}{lccc}
\toprule
Method (Qwen 7B)&50\%: EM/ANLS&75\%: EM/ANLS&85\%: EM/ANLS\\
\midrule
Native&88.49/.9465&88.49/.9465&88.49/.9465\\
Value B16&84.17/.9061&65.47/.7664&41.73/.5526\\
End-Attention&74.10/.8116&46.76/.5489&35.25/.4264\\
Energy&69.06/.8092&37.41/.4476&21.58/.3128\\
SnapKV-style&71.22/.7687&43.17/.5506&23.02/.3089\\
DivPrune, embeddings&\textbf{85.61}/\textbf{.9293}&\textbf{75.54}/\textbf{.8569}&\textbf{66.91}/\textbf{.7797}\\
DivPrune, last Values&71.94/.8200&50.36/.6238&31.65/.4752\\
CDPruner, LLM-space&83.45/.8921&76.26/.8425&63.31/.7434\\
VL-Cache, reimplemented&87.77/.9441&85.61/.9296&84.17/.9239\\
\bottomrule
\end{tabular}
\end{table*}

\begin{table*}[htbp]
\caption{Two model sizes, ANLS at 75\% / 85\% eviction}
\label{tab:modelanls}
\centering\small
\begin{tabular}{lcc}
\toprule
Method&Qwen 7B&Qwen 3B\\
\midrule
Native&.9465&.9060\\
Max-min, embeddings&\textbf{.8569}/\textbf{.7797}&.7469/.6049\\
Log-det, cosine embeddings&.8562/.7408&\textbf{.7620}/\textbf{.6668}\\
Max-min, middle Values&.8083/.6717&.7134/.6345\\
Log-det, scaled embeddings&.7170/.4613&.6965/.5115\\
Log-det, last Values&.7677/.6041&.4270/.2236\\
Log-det, last Values, gated&.7664/.5526&.3720/.2006\\
Log-det, all-layer Values&.8239/.6762&.6588/.4742\\
End-of-image attention&.5489/.4264&.5019/.3437\\
SnapKV-style&.5506/.3089&.4106/.2473\\
CDPruner, LLM-space&.8425/.7434&.7290/.6382\\
VL-Cache, reimplemented&.9296/.9239&.9093/.8870\\
\bottomrule
\end{tabular}
\end{table*}

%-------------------------------------------------------------
%\subsection{Pseudo-Queries and Layer Allocation}

The three fixed prompts are ``What is written in this document?'', ``List the numbers, dates and names that appear in this document.'' and ``What are the titles, headings and labels in this document?''. Each is appended separately to the shared image cache, and token scores and attention densities are averaged over the three before allocation and ranking, at the cost of three short suffix passes per page. The effective rank uses an FP64 eigendecomposition of $V_{\ell h}^\top V_{\ell h}$ for each layer and raw Value head, with small negative eigenvalues clipped to zero, averaged over the unique KV heads. The permutation control permutes the rounded layer budgets once per page with a seeded permutation that is shared by both eviction ratios, and it does not select random tokens.

%-------------------------------------------------------------
% \subsection{Selection Study on the Training Subset}

Before the merge, a training-subset study crossed sequential and B16 selection with ridge $\delta\in\{1,10\}$, all on normalized embeddings and the same images and questions, with the variant of highest unweighted mean over the six task and budget cells to be selected. \autoref{tab:train2x2} shows the result, in which sequential selection with $\delta=1$ is selected (mean 59.54 against 57.97 for B16 with $\delta=1$). The best variant for each task and budget is in bold. Selection times include normalization, Gram formation and all 256 pivots, measured as the median of three synchronized repetitions after one warm-up and then as the median over images, so that on CUDA the sequential path is also faster. On the full validation sets, however, sequential selection gives no improvement over B16 (\autoref{tab:seqval}, all Holm-adjusted $p=1$), and B16 was kept for the merge study.

\begin{table}[htbp]
\centering
\begin{minipage}[t]{0.49\textwidth}
\caption{Selection study on the training subset}
\label{tab:train2x2}
\centering\small\setlength{\tabcolsep}{2.7pt}
\begin{tabular}{lccccc}
\toprule
Task&Variant&256&128&64&ms\\
\midrule
DocVQA&B16, $\delta=1$&69.92&46.64&27.32&44.21\\
DocVQA&Seq., $\delta=1$&\textbf{70.70}&\textbf{48.88}&\textbf{28.43}&38.63\\
DocVQA&B16, $\delta=10$&67.13&43.79&26.53&44.47\\
DocVQA&Seq., $\delta=10$&69.36&44.25&25.17&38.48\\
TextVQA&B16, $\delta=1$&77.98&71.06&54.91&44.28\\
TextVQA&Seq., $\delta=1$&\textbf{79.60}&72.57&57.05&38.63\\
TextVQA&B16, $\delta=10$&79.40&73.55&57.05&44.52\\
TextVQA&Seq., $\delta=10$&78.96&\textbf{74.35}&\textbf{60.96}&38.45\\
\bottomrule
\end{tabular}
\end{minipage}\hfill
\begin{minipage}[t]{0.49\textwidth}
\caption{Sequential against B16 / full validation}
\label{tab:seqval}
\centering\small\setlength{\tabcolsep}{2.5pt}
\begin{tabular}{lccccc}
\toprule
Task&$K$&B16&Seq.&Diff.&95\% CI\\
\midrule
DocVQA&256&65.86&65.53&$-0.33$&[$-1.20$, +0.57]\\
DocVQA&128&45.34&44.87&$-0.48$&[$-1.52$, +0.56]\\
DocVQA&64&27.43&27.05&$-0.37$&[$-1.40$, +0.66]\\
TextVQA&256&77.03&77.31&+0.28&[$-0.33$, +0.87]\\
TextVQA&128&70.19&69.79&$-0.39$&[$-1.35$, +0.54]\\
TextVQA&64&56.48&55.89&$-0.59$&[$-1.75$, +0.52]\\
\bottomrule
\end{tabular}
\end{minipage}
\end{table}

%-------------------------------------------------------------
% \subsection{Validation Details and Cost}

\autoref{tab:allchanges} lists the change caused by the merge on all seven benchmarks. Only the six DocVQA and TextVQA contrasts carry the paired inference of \autoref{tab:mergeval}. The merge adds little to the cost of selection. On the training subset, the median time of selection and merge together is 42.96, 42.78 and 42.70\,ms for DocVQA at 256, 128 and 64 tokens and 43.08, 42.90 and 42.81\,ms for TextVQA, of which the merge alone takes about 1.0 to 1.2\,ms. \autoref{tab:cost} reports the time to first token of the unmerged \TKE\ with the same 16 teacher-forced continuation tokens, excluding pre-processing and warm-up, together with the KV bytes of the cache, including its non-visual positions. The benefit of query-agnostic compression appears when an image receives several questions. \autoref{tab:reuse} uses nine DocVQA images with at least five questions each, taking the first one, three and five questions. The speedup compares \TKE\ reusing the image features and the mask with the same method recomputing them for every question, while the decoder cache is new for each question. With five questions, the amortized selection time drops to under 9\,ms per question and the speedup reaches 1.84 to 2.19. Beyond Qwen, the unmerged method was also run on LLaVA-OneVision-Qwen2-7B \citep{li2024onevision} with its official AnyRes processing, counting all packed image positions within $K$. The mean number of visual tokens is 7224.3 on DocVQA and 5182.7 on TextVQA, so the same $K$ means a much stronger compression than on Qwen. The native scores are 73.96 and 68.31, and the pruned scores are 26.68 and 47.97 at 256 tokens, 18.92 and 39.00 at 128 and 12.52 and 26.06 at 64, which correspond to 36.08 and 70.23\%, 25.57 and 57.10\% and 16.93 and 38.15\% of the native scores.

\begin{table}[htbp]
\caption{Merge minus B16 on all benchmarks}
\label{tab:allchanges}
\centering\small
\begin{tabular}{lccc}
\toprule
Benchmark&256&128&64\\
\midrule
MME&$-25.17$&+11.58&+56.65\\
TextVQA&+0.51&+0.74&+1.61\\
DocVQA&+1.65&+1.72&+2.52\\
AI2D&$-0.32$&$-0.16$&$-0.06$\\
MMMU&+0.11&+0.67&$-1.11$\\
MMBench-EN&+0.09&$-0.26$&$-0.77$\\
MMBench-CN&+0.09&$-0.52$&+2.06\\
\bottomrule
\end{tabular}
\end{table}

\begin{table}[htbp]
\centering
\begin{minipage}[t]{0.49\textwidth}
\caption{Time to first token}
\label{tab:cost}
\centering\small\setlength{\tabcolsep}{3pt}
\begin{tabular}{lccc}
\toprule
Task, $K$&TTFT (ms)&Speedup&KV MiB\\
\midrule
DocVQA, 1296&639.48&1.000&73.01\\
DocVQA, 256&419.12&1.529&16.13\\
DocVQA, 128&375.76&1.706&9.13\\
DocVQA, 64&357.65&1.788&5.63\\
TextVQA, 1296&640.74&1.000&73.01\\
TextVQA, 256&419.52&1.528&16.13\\
TextVQA, 128&376.00&1.704&9.13\\
TextVQA, 64&358.49&1.789&5.63\\
\bottomrule
\end{tabular}
\end{minipage}\hfill
\begin{minipage}[t]{0.49\textwidth}
\caption{Several questions per image}
\label{tab:reuse}
\centering\footnotesize\setlength{\tabcolsep}{1pt}
\begin{tabular}{ccccccc}
\toprule
$K$&Quest.&Images&\multicolumn{2}{c}{Selection (ms)}&TTFT (ms)&Speedup\\
&&&total&per quest.&per quest.&\\
\midrule
256&1&9&43.68&43.68&419.93&0.999\\
256&3&9&43.68&14.56&212.01&1.596\\
256&5&9&43.68&8.74&170.35&1.836\\
128&1&9&43.71&43.71&375.75&1.001\\
128&3&9&43.71&14.57&168.62&1.691\\
128&5&9&43.71&8.74&126.92&2.035\\
64&1&9&43.87&43.87&358.65&1.000\\
64&3&9&43.87&14.62&150.58&1.866\\
64&5&9&43.87&8.77&109.16&2.193\\
\bottomrule
\end{tabular}
\end{minipage}
\end{table}

%-------------------------------------------------------------
% \subsection{Implementation and Numerical Controls}

Configurations freeze source and model hashes, dataset fingerprints, image and question identifiers, and methods. Per-question outputs and document receipts support resumption. DivPrune follows \href{https://github.com/vbdi/divprune/tree/799e2d950aa01ba7860907f5a6d86061f885dca6}{commit~799e2d9}, and the CDPruner Qwen path follows OpenVINO GenAI \href{https://github.com/openvinotoolkit/openvino.genai/tree/33e81a06edf05a206f6472b82946a506335eb9e8}{commit~33e81a0}. Merge and attribution statistics use base seed 20261218 plus the contrast index, with offset 100 for the secondary DivPrune gain family. P2 uses Python 3.11, PyTorch 2.14.1, CUDA 12.6, Transformers 4.57.1 and datasets 5.0.0. Qwen revisions are \seqsplit{cc594898137f460bfe9f0759e9844b3ce807cfb5} (7B) and \seqsplit{66285546d2b821cf421d4f5eb2576359d3770cd3} (3B). P1 regression reproduces three pages, 33 questions and 429 stored predictions exactly in text, token identifiers, EM/ANLS, positions and bytes. The 3B acceptance covers three pages, 17 questions and 391 controls for full versus split prefill, keep-all shared/per-layer masks, and compact versus dense-masked generation. Generated tokens match, with maximum logit difference $3.35\times10^{-4}$ against tolerance $10^{-3}$. At each P2 budget, native versus keep-all manual prefill gives identical generated tokens and zero maximum last-position prefill logit difference, with peak GPU allocations of about 8.2 and 7.7\,GiB. Generation caps are 32 for DocVQA/TextVQA, 16 for MME/AI2D, 128 for MMMU, 1024 for MMBench-EN and 256 for MMBench-CN. Greedy decoding inherits repetition penalty 1.05. MMMU retains multi-image and text-only handling, with $K$ per image. MMBench uses circular grouping and static extraction, counting unresolved answers as wrong without an external judge. Metrics are MME perception score, AI2D exact match and MMMU task accuracy. At $K=256/128/64$, unmerged outputs reach the generation cap in 8/5/13 of 5349 DocVQA questions and 12/8/18 of 5000 TextVQA questions.

\end{document}